\documentclass[runningheads]{llncs}

\usepackage{accv}

\usepackage{accvabbrv}

\usepackage{graphicx}
\usepackage{booktabs}
\usepackage{multirow}
\usepackage{array,tabularx}
\usepackage{amsmath}

\usepackage{pgfplots}
\pgfplotsset{compat=1.18}

\usepackage[accsupp]{axessibility}  

\usepackage{hyperref}

\usepackage{orcidlink}

\begin{document}

\title{Beyond Single Sentences: Composed Image Retrieval with Long-Form Modification Texts}

\titlerunning{Composed Image Retrieval with Long-Form Modification Texts}

\author{Junyeong Jang \orcidlink{0009-0002-5797-241X} \and
Seongwon Lee\thanks{Corresponding author.} \orcidlink{0000-0002-7077-5595}}

\authorrunning{J.~Jang and S.~Lee}

\institute{School of Electrical Engineering, Kookmin University,
Seoul, South Korea\\
\email{\{junyoung0825, sungonce\}@kookmin.ac.kr}}

\maketitle

\begin{abstract}
Existing Composed Image Retrieval (CIR) datasets rely on short, single-sentence modification texts. Such texts are often ambiguous and provide insufficient descriptions of compound visual changes, resulting in limited supervision for learning fine-grained image-text composition. To address this limitation, we introduce L-CIRR, a new benchmark built on CIRR that provides long, detailed modification texts for each image pair. We further propose PACE (Progressive text Accumulation for Composed image rEtrieval), a retrieval framework designed to effectively exploit this richer supervision through two key components. First, progressive text accumulation, which incrementally integrates textual information sentence by sentence, constructs increasingly discriminative query representations. Second, multi-step hard negative mining exploits the intermediate embeddings from each accumulation step to mine hard negatives, facilitating more effective representation learning throughout training. Extensive experiments demonstrate that PACE, trained with the fine-grained supervision of L-CIRR, consistently outperforms existing methods on both fine-grained and general-purpose retrieval benchmarks while remaining robust to substantial variations in modification text length. The code and dataset are available at \url{https://junyeong825.github.io/PACE}.
\end{abstract}

\section{Introduction}
\label{sec:intro}

Image retrieval has become a fundamental task in computer vision, enabling a wide range of applications, including e-commerce product search, visual recommendation, and content-based media exploration\cite{lee2024correlation, lee2022correlation, lee2023revisiting, woo2026hypevpr, cao2020unifying}. Among its variants, Composed Image Retrieval (CIR) has emerged as a particularly expressive retrieval paradigm, where a target image is specified by jointly providing a reference image and a natural language modification describing the desired visual changes. By combining visual and textual cues, CIR allows users to express retrieval intent more precisely than image-only or text-only search. Recent advances in vision-language models have substantially improved CIR performance, driven in large part by benchmark datasets such as CIRR \cite{liu2021image} and FashionIQ \cite{wu2021fashion}, which provide triplets of reference images, modification texts, and corresponding target images.

\begin{figure}[!t]
\centering
\includegraphics[trim=0cm 15cm 1cm 0cm, clip, width=1\textwidth]{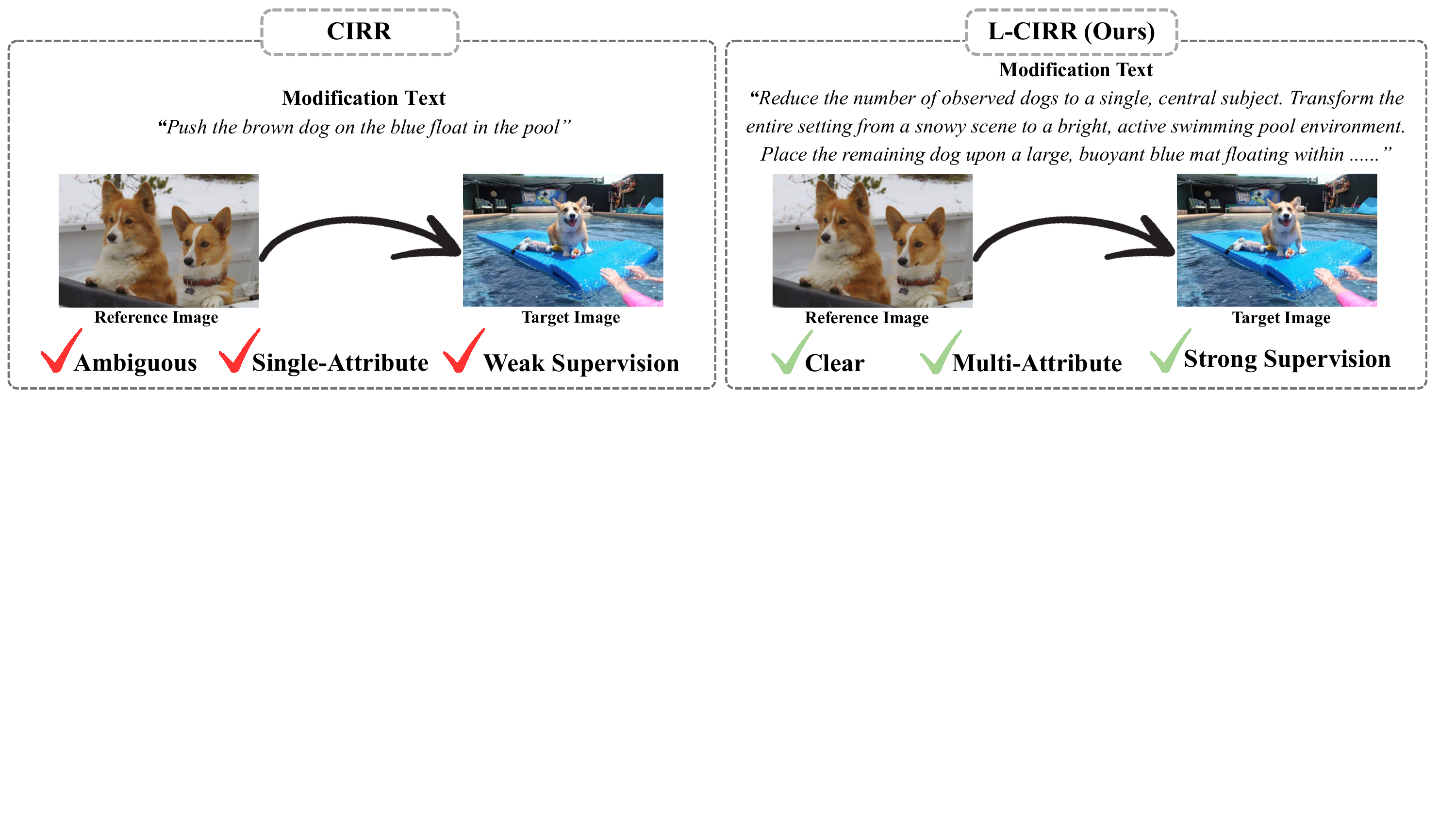}
\caption{Comparison between a conventional CIR benchmark (CIRR \cite{liu2021image}) and our proposed benchmark (L-CIRR) for the same image pair. While existing benchmarks provide only a brief, ambiguous, single-attribute text with weak supervision, L-CIRR provides a long, detailed modification text that clearly describes multiple fine-grained visual changes, offering substantially stronger supervision for composed image retrieval.}
\label{fig:1}
\end{figure}

Despite this progress, existing CIR benchmarks share a fundamental limitation: their modification texts are restricted to short, single-sentence descriptions. Such descriptions are often ambiguous and typically capture only a small subset of the visual differences between the reference and target images, providing weak supervision for learning fine-grained image-text composition. As illustrated in \cref{fig:1}, they fail to adequately describe compound visual changes involving multiple object attributes, spatial relationships, scene context, and semantic modifications. In contrast, real-world retrieval queries frequently involve multiple simultaneous modifications that cannot be faithfully expressed in a single sentence. Consequently, current CIR benchmarks remain poorly aligned with realistic retrieval scenarios, limiting both the expressiveness of user queries and the discriminative capability of retrieval models.

To bridge this gap, we introduce L-CIRR, a new benchmark that extends CIRR with long-form modification texts for every image pair. Unlike existing benchmarks that rely on brief, coarse annotations, L-CIRR provides detailed multi-sentence descriptions that explicitly capture diverse visual changes, offering substantially richer supervision for composed image retrieval. By preserving the original image pairs while replacing only the modification texts, L-CIRR establishes a realistic and challenging benchmark for evaluating fine-grained retrieval under long-form language supervision.
 
However, richer supervision alone is insufficient. Existing CIR models are designed under the assumption that modification texts consist of a single brief sentence and therefore cannot fully exploit long-form descriptions. To address this challenge, we propose PACE, a retrieval framework built upon two complementary components. The first, progressive text accumulation, incrementally refines the query representation by integrating textual information sentence by sentence, allowing the model to preserve the contribution of each fine-grained modification instead of compressing all textual information into a single representation. The second, multi-step hard negative mining, exploits the intermediate query embeddings produced throughout the accumulation process to mine informative hard negatives, facilitating more effective representation learning. Together, these components enable PACE to fully leverage the richer supervision provided by L-CIRR.
 
Extensive experiments demonstrate that PACE consistently outperforms existing approaches on both L-CIRR and CIRR, achieving state-of-the-art performance while remaining robust across substantial variations in modification text length. Furthermore, our experiments reveal that long-form textual supervision alone leads to significant performance improvements even for existing CIR models, highlighting the importance of moving beyond conventional single-sentence benchmarks.

Our contributions are summarized as follows:
\begin{enumerate}
\item We introduce L-CIRR, the first benchmark for long-form composed image retrieval, which augments CIRR with long, detailed modification texts to provide substantially richer supervision for fine-grained retrieval.
\item We propose PACE, a retrieval framework for long-form composed image retrieval that progressively accumulates textual information sentence by sentence to construct discriminative query representations.
\item We introduce Multi-Step Hard Negative Mining (MHNM), which exploits intermediate query representations to mine informative hard negatives throughout the accumulation process, facilitating more effective representation learning.
\item Extensive experiments demonstrate that PACE achieves state-of-the-art performance on both L-CIRR and CIRR while remaining robust across substantial variations in modification text length.
\end{enumerate}

\section{Related Work}

\subsection{Composed Image Retrieval}

Composed Image Retrieval (CIR) aims to retrieve a target image by jointly reasoning over a reference image and a natural language modification describing the desired visual changes. Early CIR methods primarily focused on designing effective image-text composition mechanisms. TIRG \cite{vo2019composing} introduced a gated residual fusion strategy to combine visual and textual features, while ARTEMIS \cite{delmas2022artemis} employed attention-based matching to better capture the relative importance of visual and textual information during retrieval. Large-scale vision-language pretraining has substantially advanced CIR. Recent methods adopt pretrained models such as CLIP \cite{radford2021learning} and BLIP-2 \cite{li2023blip2} as retrieval backbones, exploiting their visual-semantic alignment to learn discriminative multimodal representations \cite{baldrati2022effective,baldrati2023composed,xing2025context,yan2024dual, ventura2024covr}. Beyond supervised learning, several zero-shot approaches exploit these pretrained models to perform CIR without task-specific optimization \cite{saito2023pic2word,gu2024language,baldrati2023zero,karthik2024vision,tang2025reason,sun2025cotmr,tang2025missing,wang2025generative, li2025hierarchy,suo2024knowledge}.

Despite these architectural advances, nearly all existing methods are developed and evaluated under the assumption that modification texts consist of a single brief sentence. Consequently, existing CIR models are optimized for coarse textual supervision and are not designed to exploit richer multi-sentence descriptions or progressively integrate fine-grained modifications. Our work addresses this limitation by introducing long-form textual supervision together with a retrieval framework specifically designed for progressive query composition.

\subsection{Dataset Construction with Vision-Language Models}

Large vision-language models (VLMs) enable automated construction and enrichment of vision-language datasets. Modern generative VLMs such as BLIP-2 \cite{li2023blip2}, LLaVA \cite{liu2023visual}, GPT-4o \cite{hurst2024gpt4o}, and Gemini \cite{gemini2023} produce detailed, semantically coherent image descriptions at scale, reducing annotation cost while improving richness. These capabilities have increasingly been exploited for automatic dataset construction, including generating synthetic captions, enriching existing annotations, or constructing supervision for retrieval and video understanding tasks \cite{gu2024compodiff, zhang2024magiclens, ventura2024covr2,ventura2024covr}. Such VLM-generated descriptions provide substantially richer semantic supervision than conventional short captions, benefiting downstream representation learning. ShareGPT4V \cite{chen2024sharegpt4v} further demonstrates that GPT-4V-quality synthetic descriptions can effectively replace or complement manual annotations at scale.

Inspired by these advances, we construct L-CIRR by extending CIRR with long-form modification texts generated by Gemini. Unlike previous CIR benchmarks that rely on short, ambiguous modification texts, L-CIRR provides detailed multi-sentence descriptions that comprehensively characterize the visual differences between reference and target images while preserving the original benchmark protocol. As a result, L-CIRR enables substantially richer supervision for learning fine-grained image-text composition and provides a more realistic benchmark for composed image retrieval.

\subsection{Hard Negative Mining}

Hard negative mining is an effective strategy for learning discriminative representations, motivated by the observation that randomly sampled negatives provide limited training signal \cite{lee2021cosmo, huynh2022boosting}. FaceNet \cite{schroff2015facenet} demonstrated the effectiveness of mining difficult samples within a mini-batch, while dense retrieval methods such as ANCE \cite{xiong2020approximate} periodically refresh negatives from the model's own retrieval results to maintain challenging supervision. Similar strategies have been widely adopted in vision-language retrieval, where informative negatives improve cross-modal representation learning \cite{robinson2020contrastive}.

In composed image retrieval, QuRe \cite{kwak2025} introduced query-aware hard negative sampling and demonstrated that informative negatives improve retrieval performance. However, it also reported that applying hard negative mining on existing CIR benchmarks may introduce false negatives because the coarse, single-sentence annotations often correspond to multiple plausible target images.

Different from previous approaches that mine negatives solely from the final query representation, our method exploits intermediate query representations produced throughout progressive text accumulation. This enables hard negatives to be collected across multiple accumulation stages, providing more diverse and informative supervision while naturally complementing the fine-grained annotations of L-CIRR.

\section{L-CIRR Dataset}

L-CIRR extends CIRR with long, detailed modification texts for each image pair. We describe the construction process and analyze the resulting annotations below.

\begin{table}[!t]
\centering
\caption{Comparison of dataset characteristics and modification text statistics across different CIR benchmarks.}
\label{tab:dataset_statistics}
\resizebox{\linewidth}{!}{
\begin{tabular}{c c c c c c c}
\toprule
Dataset & Data Type & Tools Used & Avg Length & Avg Attribute & Avg Object & Avg Unique Token \\
\midrule
FashionIQ \cite{wu2021fashion}    & Synthetic  & -                & 11.9  & 2.9  & 2.3  & 9.5  \\
CIRCO \cite{baldrati2023zero}        & Real-world  & SEARLE           & 10.5  & 0.9  & 2.4  & 9.7  \\
CIRR \cite{liu2021image}        & Real-world & AMT              & 11.8  & 1.1  & 3.5  & 11.0 \\
L-CIRR (Ours)& Real-world & Gemini-2.5-Flash & \textbf{113.7} & \textbf{21.5} & \textbf{27.5} & \textbf{76.7} \\
\bottomrule
\end{tabular}
}
\end{table}

\subsection{Dataset Construction}

L-CIRR is constructed by extending the existing CIRR dataset \cite{liu2021image} 
with long, detailed modification texts generated by a Vision-Language Model (VLM). 
Each triplet in CIRR follows the form $(I_r, T, I^+)$, where $T$ is a brief, 
single-sentence modification text. For each triplet, the reference image $I_r$ and 
the target image $I^+$ are jointly provided as input to Gemini-2.5-Flash 
\cite{gemini2023} alongside a prompt, which instructs the model 
to produce a comprehensive, multi-sentence modification text of the visual differences 
between the two images. The resulting long modification text $T_l$ replaces the 
original $T$ to form a new triplet $(I_r, T_l, I^+)$. As a result, L-CIRR shares 
the same image pairs as CIRR but provides substantially more expressive modification 
texts.

L-CIRR provides training and validation splits constructed from the corresponding 
CIRR splits. A test split could not be constructed, as the CIRR test set does not 
publicly release ground-truth target image annotations, precluding VLM-based 
generation of $T_l$ for those image pairs. Qualitative comparisons between $T$ and 
$T_l$ for the same image pairs, as well as the full prompt used for text generation, 
are provided in the supplementary material.

\subsection{Dataset Analysis}

\noindent\textbf{Comparison with Existing CIR Datasets.}
\Cref{tab:dataset_statistics} presents a statistical comparison of L-CIRR against
existing CIR benchmarks \cite{liu2021image, wu2021fashion, baldrati2023zero} across several linguistic dimensions. Regardless of whether
they are constructed from real-world annotations or synthetic generation, existing
benchmarks share a common characteristic: their modification texts are consistently
short, averaging around 10 to 12 tokens per text, with limited attribute and object
coverage. In contrast, L-CIRR texts average 113.7 tokens, 21.5 attributes, and 27.5
objects per text, representing a substantially larger scale across all measured
dimensions. Notably, the average number of unique tokens per text grows from around
10 in existing benchmarks to 76.7 in L-CIRR, indicating broader vocabulary coverage alongside the increase in description length. Taken together, these statistics confirm that L-CIRR provides
modification texts that are not only longer but also richer in semantic diversity and
descriptive precision compared to all existing benchmarks, making it a substantially
more expressive benchmark for fine-grained composed image retrieval. 

\begin{figure}[!t]
\centering
\includegraphics[trim=0cm 13cm 10cm 0cm, clip,width=1\textwidth]{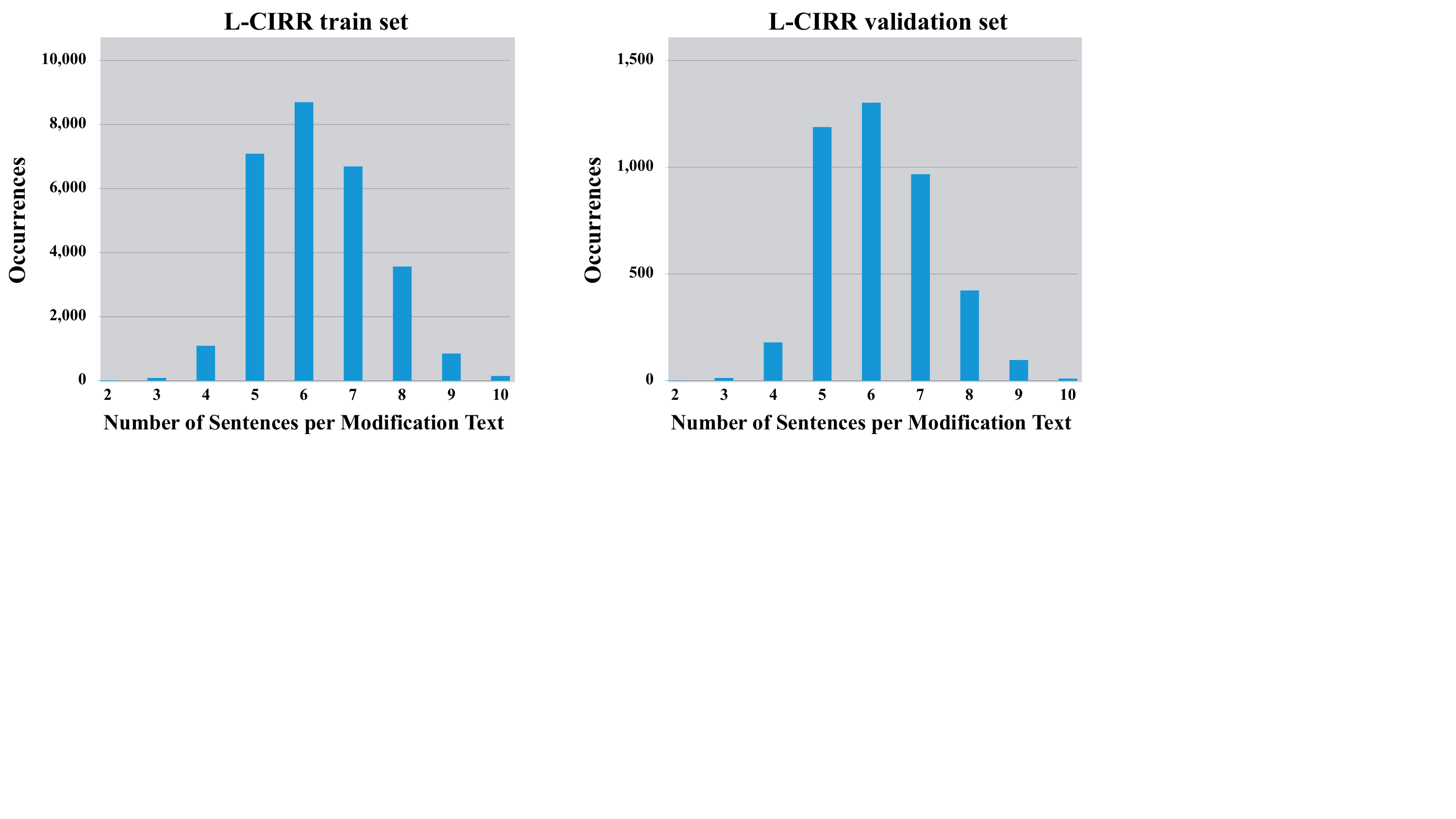}
\caption{Distribution of the number of sentences per modification text in the L-CIRR training set (left) and validation set (right).}
\label{fig:5}
\end{figure}

\noindent\textbf{Dataset Statistics.}
As illustrated in \cref{fig:5}, the 
modification texts in L-CIRR consist of varying numbers of sentences, ranging from 
2 to 10 per text, with the distribution peaking at 6 sentences in both splits. This 
variability in text length reflects the reality that meaningful visual modifications 
rarely reduce to a single atomic change; rather, they often involve simultaneous 
alterations across multiple attributes, objects, and contextual elements. By 
accommodating this natural variability, L-CIRR more faithfully mirrors real-world 
retrieval scenarios in which users express complex and compound modification intents, 
offering substantially richer supervision compared to benchmarks where every 
modification text is constrained to a single sentence.

\section{Method}

\subsection{Problem Definition and Overview}
Composed Image Retrieval (CIR) aims to retrieve a target image $I^+ \in \mathcal{G}$ 
from a gallery $\mathcal{G}$ given a query composed of a reference image $I_r$ and 
a natural language modification text $T$, which describes the desired visual changes 
from $I_r$ to $I^+$. Formally, the goal is to learn a scoring function:
\begin{align}
f(I_r, T, I^+) > f(I_r, T, I^j), \quad \forall I^j \in \mathcal{G} \setminus \{I^+\},
\end{align}
where $f(\cdot)$ denotes a similarity scoring function between the multimodal query and a candidate gallery image, ensuring that the positive target image is ranked above all others.

\begin{figure}[!t]
\centering
\includegraphics[trim=0cm 4.5cm 0cm 0cm, clip,width=1\textwidth]{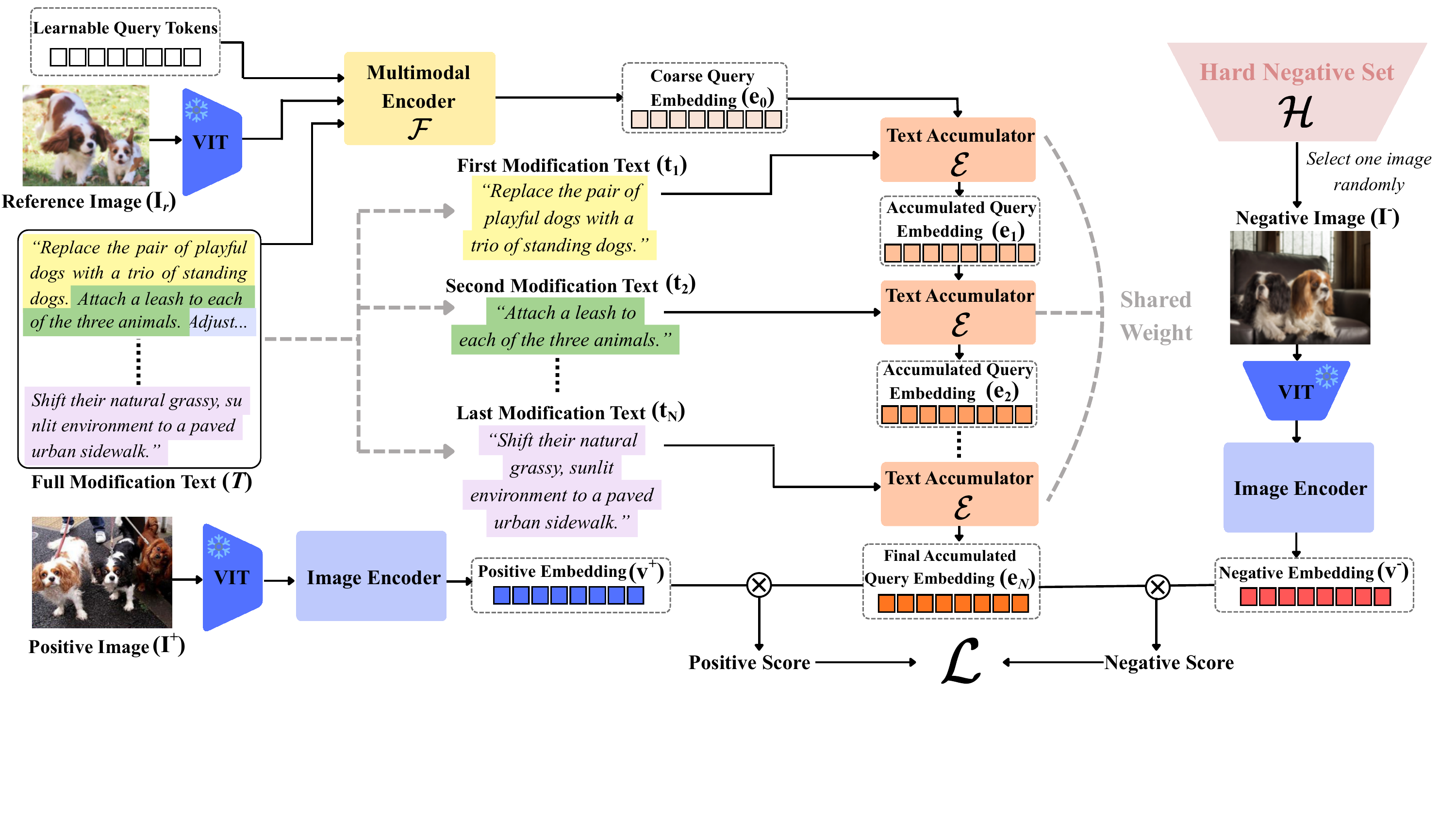}
\caption{Overview of PACE framework. The reference image and full modification text are fed into the Multimodal Encoder to produce a coarse query embedding, which is progressively enriched with increasingly detailed textual information sentence by sentence through a stack of shared-weight Text Accumulators. The resulting final accumulated query embedding is optimized to distinguish the positive target from hard negative images.}
\label{fig:2}
\end{figure}

\begin{figure}[!t]
\centering
\includegraphics[trim=0cm 7cm 0cm 0cm, clip,width=1\textwidth]{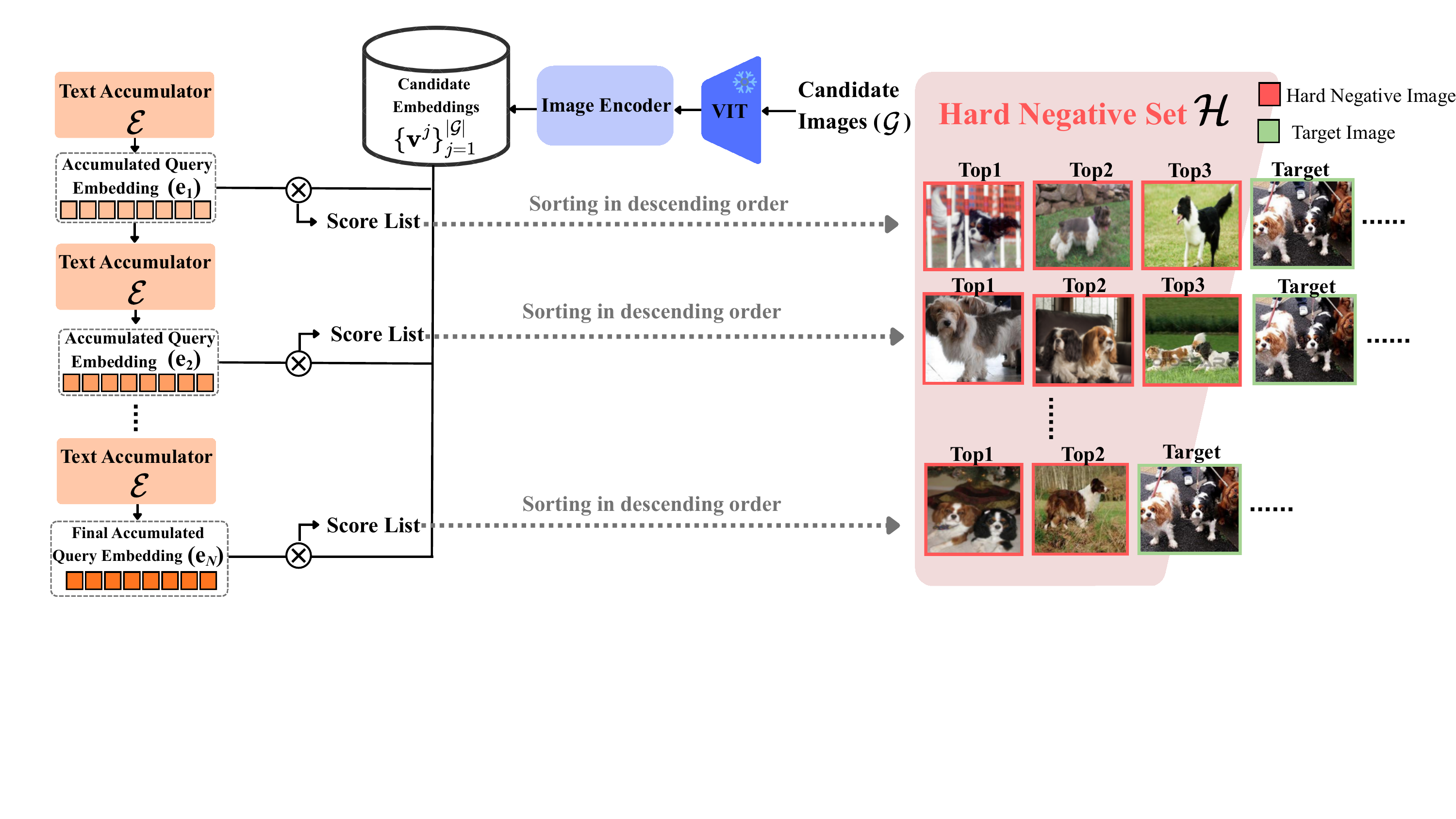}
\caption{Illustration of the Multi-Step Hard Negative Mining process. At each accumulation step, the accumulated query embedding is used to score and rank all candidate images in descending order. Images that rank higher than the target are collected as hard negative candidates, and the union across all steps forms the final Hard Negative Set from which negative samples are drawn during training.}
\label{fig:3}
\end{figure}

In conventional CIR settings, $T$ consists of a single brief sentence. In this 
work, we extend this formulation to multi-sentence modification texts. We write
$T = \{t_1, t_2, \ldots, t_N\}$ for $N$ sentences describing fine-grained visual changes. To effectively 
leverage such rich textual supervision, we propose PACE, a CIR model 
designed around two key components: progressive text accumulation and a multi-step hard 
negative mining strategy. An overview of PACE is illustrated in \cref{fig:2} 
and the multi-step hard negative mining strategy is illustrated in \cref{fig:3}.

\subsection{Progressive Text Accumulation}

\noindent\textbf{ Multimodal Encoder.} The reference image $I_r$ is first passed through a ViT to extract visual features $f_r \in \mathbb{R}^{P \times D}$, where $P$ denotes the number of image patches and $D$ denotes the feature dimension. The extracted features, together with the full modification text $T$ and a set of learnable query tokens $Q \in \mathbb{R}^{L \times D}$, where $L$ denotes the number of query tokens, are then fed into a multimodal encoder $\mathcal{F}$. The multimodal encoder produces a coarse query embedding by conditioning the learnable tokens on both the visual content of the reference image and the overall textual context:
\begin{align}
\mathbf{e}_0 = \mathcal{F}(f_r, T, Q) \in \mathbb{R}^{L \times D}.
\end{align}
Rather than encoding every fine-grained modification, the coarse query embedding $\mathbf{e}_0$ serves as an initial representation that is progressively refined through subsequent accumulation steps.

\noindent\textbf{Text Accumulators.} To progressively incorporate fine-grained 
information from each sentence of the modification text, we employ a sequence of 
$N$ text accumulators $\{\mathcal{E}_1, \mathcal{E}_2, \ldots, \mathcal{E}_N\}$ 
with shared weights. At each step $n$, the accumulated embedding from the previous 
step $\mathbf{e}_{n-1}$ and the $n$-th sentence $t_n$ are jointly fed into the accumulator, 
producing a refined query embedding $\mathbf{e}_n$:
\begin{align}
\mathbf{e}_n = \mathcal{E}_n(\mathbf{e}_{n-1}, t_n) \in \mathbb{R}^{L \times D}, 
\quad n = 1, 2, \ldots, N.
\end{align}
This design allows the model to attend to each fine-grained modification in 
sequence, preserving the distinct contribution of every sentence rather than 
compressing all textual information at once. The final output $\mathbf{e}_N \in 
\mathbb{R}^{L \times D}$, referred to as the final accumulated query embedding, 
represents the fully accumulated modification information applied to the reference 
image context.

Since samples within a mini-batch contain different numbers of sentences, we 
set the number of accumulation steps to $N_{\max}$, the maximum sentence count in 
the batch. For samples with fewer than $N_{\max}$ sentences, a sentence-level 
masking mechanism is applied so that accumulator outputs beyond the sample's actual 
sentence count do not contribute to the embedding update, ensuring uniform 
processing across all samples without introducing spurious information from padding 
steps. At inference time, the same principle is applied: the model performs exactly $N$ accumulation steps corresponding to the number of sentences in the input modification text, and the final accumulated embedding is used directly for retrieval.

\subsection{Multi-Step Hard Negative Mining}
\label{sec:hns}

A critical factor in learning discriminative representations for CIR is the quality 
of negative samples used during training. Random negatives, which are trivially 
dissimilar to the target, provide weak training signal and fail to push the model 
toward fine-grained discrimination. We therefore introduce a Multi-Step Hard 
Negative Mining strategy that periodically identifies challenging candidates that 
the model is most likely to confuse with the positive target.

Specifically, all candidate images in the gallery $\mathcal{G}$ are first passed through the ViT and an image encoder to extract a single pooled candidate embedding for each image, $v^{j} \in \mathbb{R}^{D}$. For each training 
sample, the accumulated query embeddings $\{\mathbf{e}_1, \mathbf{e}_2, \ldots, 
\mathbf{e}_N\}$ produced at every accumulation step are used to score all candidate 
images. Let $\bar{\mathbf{e}}_n \in \mathbb{R}^{D}$ denote the mean-pooled query 
embedding obtained from $\mathbf{e}_n \in \mathbb{R}^{L \times D}$. The relevance score between $\bar{e}_{n}$ and a candidate image $I_{j}$ is then computed as the inner product between their pooled embeddings:
\begin{equation}
    s_{n}(I_{j}) = v^{j} \cdot \bar{e}_{n}.
\end{equation}
Candidates that rank higher than the positive target $I^+$ at step $n$ are 
collected as hard negatives:
\begin{align}
\mathcal{H}_n = \left\{ I_j \in \mathcal{G} \mid s_n(I_j) > s_n(I^+),\ 
j \neq j^+ \right\}.
\end{align}
The final hard negative set $\mathcal{H}$ is defined as the union across all 
accumulation steps:
\begin{align}
\mathcal{H} = \bigcup_{n=1}^{N} \mathcal{H}_n.
\end{align}
As the query embedding progressively incorporates more textual information across 
accumulation steps, the set of candidates that rank above the target shifts, 
with earlier steps potentially surfacing candidates confusable at a coarser level 
and later steps identifying those confusable at a finer level of detail. By taking 
the union across all steps, $\mathcal{H}$ is designed to capture hard negatives 
across multiple levels of textual granularity, providing richer and more diverse 
discriminative training signal than mining from the final embedding alone.

The reliability of this strategy is further supported by the fine-grained nature of 
L-CIRR modification texts. Since each $T_l$ in L-CIRR provides a long and highly 
detailed description of the visual differences between $I_r$ and $I^+$, the target 
image is likely to be uniquely identifiable within the gallery, suggesting that 
images ranking above the target are more likely to be true hard negatives rather 
than false negatives. This stands in contrast to coarse single-sentence benchmarks 
such as CIRR, where annotation ambiguity allows multiple gallery images to 
plausibly satisfy the described modification. Consistent with this, QuRe 
\cite{kwak2025} reported that applying the same strategy on CIRR leads to 
unstable performance due to false negatives. In contrast, as shown in 
\cref{tab:ablation_incremental}, our multi-step hard negative mining yields 
substantial and consistent performance gains when applied to L-CIRR, which we 
attribute in part to the reduced risk of false negatives afforded by its fine-grained 
annotations.

During training, negative images are randomly sampled from $\mathcal{H}$ periodically across 
epochs, compelling the model to learn finer-grained discriminative boundaries 
between the target and visually or semantically similar distractors.

\subsection{Training Objective}

During training, we obtain the pooled query representation
$\bar{\mathbf{e}}_N \in \mathbb{R}^{D}$ by mean-pooling the final
accumulated embedding $\mathbf{e}_N$. The positive target image
$I^{+}$ and a hard negative image $I^{-}$ sampled from $\mathcal{H}$
are encoded by the shared image encoder to obtain pooled image
embeddings $\mathbf{v}^{+}$ and $\mathbf{v}^{-}$, respectively.

Using the scoring function defined for mining, we compute the
final-step scores
$s_N(I^{+})=\mathbf{v}^{+}\cdot\bar{\mathbf{e}}_N$ and
$s_N(I^{-})=\mathbf{v}^{-}\cdot\bar{\mathbf{e}}_N$.
We optimize a temperature-scaled pairwise ranking loss:
\begin{equation}
-\log
\frac{\exp(s_N(I^+)/\tau)}
{\exp(s_N(I^+)/\tau)+\exp(s_N(I^-)/\tau)},
\label{eq:training_objective}
\end{equation}
where $\tau$ is a learnable temperature parameter.

Each loss term encourages the positive target to receive a higher
score than its sampled hard negative. The normalization is restricted
to this positive--negative pair and does not include other images
in the mini-batch. Intermediate-step embeddings are used to construct
$\mathcal{H}$, whereas the loss is evaluated using the final
accumulated query representation.

\section{Experiments}
\label{sec:experiments}

\subsection{Implementation Details}

The image encoder, multimodal encoder, and text accumulators are all initialized from a pretrained BLIP-2 model \cite{li2023blip2}, and ViT is initialized from the CLIP ViT/L-14 model \cite{radford2021learning}. Input images are resized to $224 \times 224$ with a padding ratio of 1.25. We use the AdamW optimizer \cite{loshchilov2017decoupled} with a batch size of 32 and train for 70 epochs. A cosine learning rate scheduler is adopted with an initial learning rate of $1 \times 10^{-5}$. The learnable temperature parameter $\tau$ is initialized at 0.07. Multi-step hard negative mining is performed periodically every 7 epochs. All experiments are conducted on a single NVIDIA L40S GPU.

\subsection{Evaluation Metrics}

We evaluate retrieval performance using two metrics from the CIRR evaluation protocol \cite{liu2021image}: R@$K$ and $\text{R}_{\text{s}}@K$. R@$K$ measures the proportion of queries for which the correct target image appears within the top-$K$ results retrieved from the full gallery, serving as the primary measure of overall retrieval accuracy. $\text{R}_{\text{s}}@K$ evaluates retrieval performance within a small subset of visually similar candidates, assessing the model's capacity for fine-grained discrimination among hard-to-distinguish images. For L-CIRR, we report R@$K$ for $K \in \{1, 5\}$ and $\text{R}_{\text{s}}@1$. For CIRR, we report R@$K$ for $K \in \{1, 5, 10, 50\}$ and $\text{R}_{\text{s}}@K$ for $K \in \{1, 2, 3\}$.

\begin{table}[!t]
\centering
\caption{Performance comparison on L-CIRR and CIRR datasets. All methods are trained on the L-CIRR training set and evaluated on both the L-CIRR validation set and the CIRR test set. All compared methods utilize BLIP-2 as their backbone. The best results are highlighted in \textbf{bold}, and the second-best results are \underline{underlined}.}
\label{tab:performance_comparison}
\resizebox{\textwidth}{!}{
\begin{tabular}{l ccc ccccccc}
\toprule
\multirow{2}{*}{Method} & \multicolumn{3}{c}{L-CIRR} & \multicolumn{7}{c}{CIRR} \\
\cmidrule(lr){2-4} \cmidrule(lr){5-11}
 & R@1 & R@5 & $\text{R}_{\text{s}}@1$ & R@1 & R@5 & R@10 & R@50 & $\text{R}_{\text{s}}@1$ & $\text{R}_{\text{s}}@2$ & $\text{R}_{\text{s}}@3$ \\
\midrule
CaLa \cite{jiang2024cala} (SIGIR'24)  & 80.32 & 97.39 & 92.44 & 39.21 & 69.49 & 80.17 & 94.41 & \textbf{71.64} & \underline{87.83} & \underline{94.75} \\
SPRC \cite{bai2024sentence} (ICLR'24) & \underline{87.66} & \underline{98.92} & \underline{95.21} & \underline{39.93} & \underline{70.70} & \underline{81.23} & \textbf{95.08} & 70.29 & 87.01 & 94.41 \\
QuRe \cite{kwak2025} (ICML'25)        & 85.86 & 98.78 & 94.59 & 37.40 & 69.06 & 79.49 & \underline{94.84} & 63.64 & 83.33 & 92.72 \\
TME \cite{li2025learning} (CVPR'25)   & 85.46 & 98.83 & 94.95 & 37.76 & 67.98 & 78.24 & 93.83 & 67.69 & 85.35 & 93.66 \\
PACE (Ours)                          & \textbf{88.35} & \textbf{99.26} & \textbf{96.10} & \textbf{40.82} & \textbf{71.64} & \textbf{81.25} & \underline{94.84} & \underline{71.42} & \textbf{87.88} & \textbf{95.06} \\
\bottomrule
\end{tabular}
}
\end{table}

\subsection{Experiment Results}

\Cref{tab:performance_comparison} reports the performance comparison between PACE and existing approaches on L-CIRR and CIRR. For a fair comparison, all models are initialized with the same BLIP-2 backbone with CLIP ViT/L-14, and all methods are trained on the L-CIRR training set and evaluated on both the L-CIRR validation set and the CIRR test set. Furthermore, since existing CIR models were originally designed for short modification texts, they inherently restrict the maximum number of input text tokens. To ensure a proper comparison under the long-text setting of L-CIRR, we removed these token length limits for all baseline methods.

On L-CIRR, PACE achieves the best performance across all metrics, attaining R@1 of 88.35, R@5 of 99.26, and $\text{R}_{\text{s}}@1$ of 96.10, outperforming the previous best model SPRC \cite{bai2024sentence} by margins of 0.69, 0.34, and 0.89 points, respectively. The performance gap is particularly notable on $\text{R}_{\text{s}}@1$, indicating that PACE is especially effective at fine-grained discrimination among visually similar candidates under long modification texts.

On CIRR, PACE achieves the best performance among the compared methods on R@1, R@5, and R@10, recording 40.82, 71.64, and 81.25, respectively, surpassing the previous best model SPRC \cite{bai2024sentence} by 0.89, 0.94, and 0.02 points. On $\text{CIRR}_{\text{sub}}$, PACE achieves the best performance on $\text{R}_{\text{s}}@2$ and $\text{R}_{\text{s}}@3$ with scores of 87.88 and 95.06, surpassing CaLa \cite{jiang2024cala} by 0.05 and 0.31 points, respectively. The strong generalization of PACE to the short-text CIRR setting further demonstrates that the progressive accumulation mechanism yields text-length-robust representations, as the model learns to effectively handle both single-sentence and multi-sentence modifications within a unified framework.

\begin{figure}[!t]
\centering
\includegraphics[trim=0cm 0.5cm 0cm 0cm, clip, width=1\textwidth]{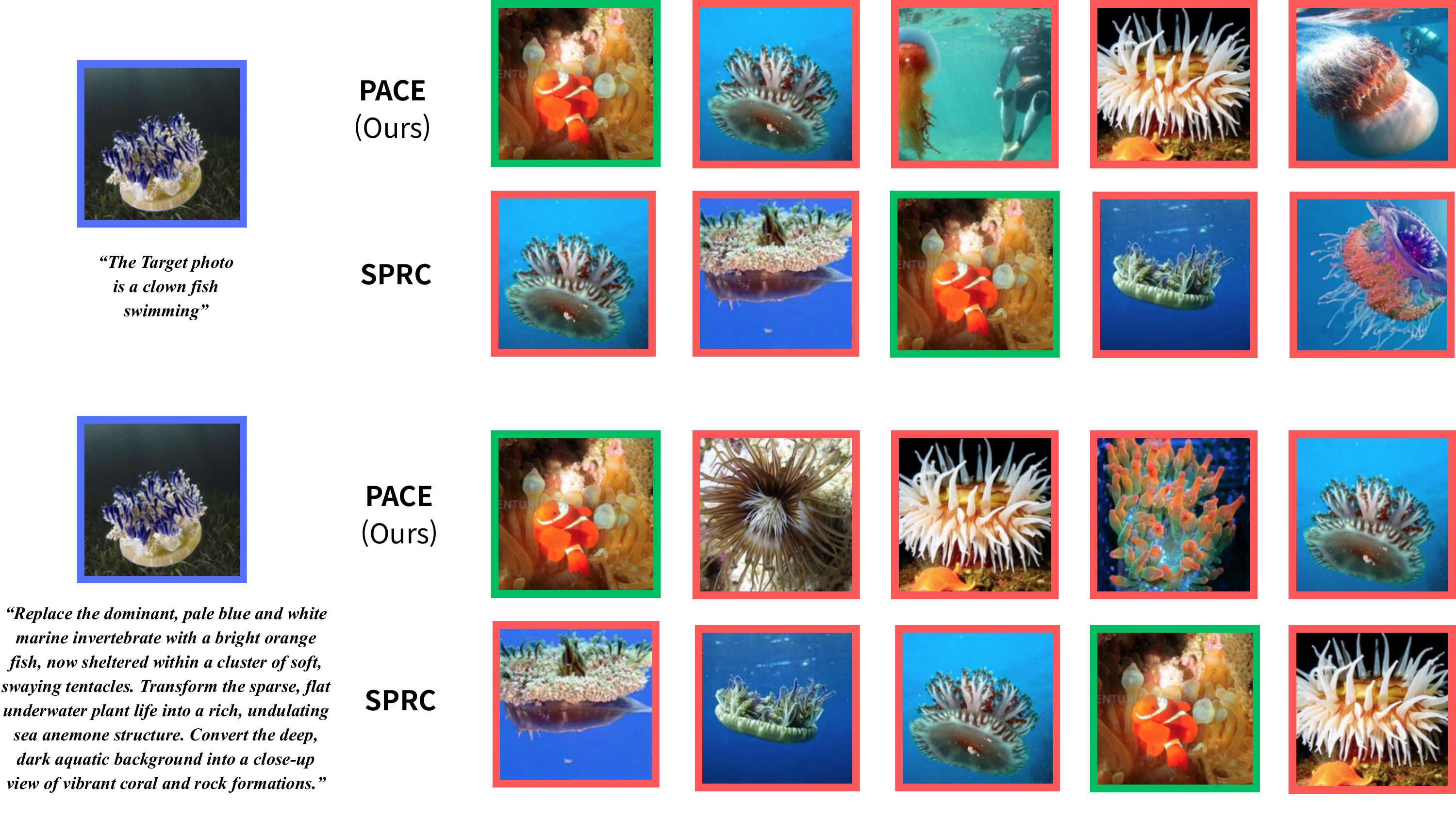}
\caption{Qualitative comparison of top-5 retrieval results between PACE and SPRC, 
both trained on L-CIRR and evaluated under CIRR (top) and
L-CIRR (bottom) on the same reference image. The blue-bordered image
denotes the reference image, the green-bordered image denotes the ground-truth
target, and the red-bordered images denote incorrectly retrieved results. PACE consistently ranks the correct target at the top-1 position under 
both query types, whereas SPRC fails to rank the target first in these examples.}
\label{fig:9}
\end{figure}

\subsection{Qualitative Results}

\Cref{fig:9} compares the top-5 retrieval results of PACE and SPRC \cite{bai2024sentence} under both short and long modification texts for the same reference image. The results reveal a key architectural difference between the two models. SPRC encodes the entire modification text in a single step regardless of its length, applying the same processing scheme to both brief and detailed queries. PACE, in contrast, adapts the number of accumulation steps to the number of sentences in the input text, processing short queries directly while progressively refining its query representation for longer, more detailed ones. This length-aware processing allows PACE to maintain strong retrieval performance across both general-purpose and fine-grained retrieval scenarios, whereas models without such a mechanism remain more sensitive to variation in query length.

\subsection{Impact of Long-Form Text Supervision}

\Cref{tab:long_form_impact} reports the retrieval performance of SPRC \cite{bai2024sentence} and QuRe \cite{kwak2025} trained and evaluated under two settings: trained on the CIRR training set and evaluated on the CIRR validation set, and trained on the L-CIRR training set and evaluated on the L-CIRR validation set, using identical model architectures. 
Replacing short modification texts with long, detailed ones yields dramatic 
performance improvements: SPRC improves R@1 by 35.69 points and QuRe by 32.64 
points, despite no changes to the model architecture or image content. These results highlight the benefit of detailed language when both training and evaluation texts are replaced; they do not isolate the effect of training supervision alone. Additional qualitative analysis is provided in the supplementary material.

\begin{table}[!t]
\centering
\caption{Impact of Long-Form Text Supervision on Existing Models. By replacing the short, ambiguous modification texts of CIRR with our rich, long-form L-CIRR descriptions (using the exact same image pairs), models achieve substantial performance improvements.}
\label{tab:long_form_impact}
\begin{tabular}{@{} l ccc c ccc c @{}}
\toprule
\multirow{2}{*}{Method} & \multicolumn{3}{c}{Train \& Eval: CIRR} & & \multicolumn{3}{c}{Train \& Eval: L-CIRR} & \multirow{2}{*}{$\Delta$ R@1} \\
\cmidrule(lr){2-4} \cmidrule(lr){6-8}
 & R@1 & R@5 & $\text{R}_{\text{s}}@1$ & \rule{0mm}{0pt} & R@1 & R@5 & $\text{R}_{\text{s}}@1$ & \\
\midrule
SPRC \cite{bai2024sentence} & 51.97 & 81.30 & 79.84 & & 87.66 & 98.92 & 95.21 & +35.69 \\
QuRe \cite{kwak2025}        & 53.22 & 83.09 & 77.78 & & 85.86 & 98.78 & 94.59 & +32.64 \\
\bottomrule
\end{tabular}
\end{table}

\section{Ablation Study}

\Cref{tab:ablation_incremental} presents an ablation study examining the contribution of each proposed component of PACE: Progressive Text Accumulation (PTA) and Multi-Step Hard Negative Mining (MHNM). Starting from a baseline that processes the full modification text in a single encoding step without hard negative mining, we incrementally add each component to isolate its individual contribution.

\subsection{Effect of Progressive Text Accumulation}

The baseline, which encodes the full modification text in a single step, achieves R@1 of 71.68 on L-CIRR and 34.94 on CIRR. Adding PTA alone improves R@1 to 74.53 on L-CIRR and 37.06 on CIRR, with consistent gains observed across all other metrics as well. This improvement indicates that progressive sentence-by-sentence accumulation yields more discriminative query representations than single-step encoding, even without hard negative training.

\subsection{Effect of Multi-Step Hard Negative Mining}

Building on top of PTA, further adding MHNM brings substantial additional gains, improving R@1 from 74.53 to 88.35 on L-CIRR and from 37.06 to 40.82 on CIRR, with similarly large improvements observed on $\text{R}_{\text{s}}@1$ and other recall metrics. These incremental gains support the benefit of combining PTA and MHNM in the evaluated configuration. While PTA alone improves the quality of the query representation, the model is still trained against randomly sampled negatives, which are often too dissimilar to the target to provide meaningful discriminative signal. MHNM addresses this gap by exposing the model to gallery images that are visually or semantically confusable with the target, compelling it to learn finer-grained decision boundaries that PTA alone cannot induce.

\begin{table}[!t]
\centering
\caption{Incremental ablation study demonstrating the contribution of each proposed component of PACE trained on L-CIRR. The best results are highlighted in \textbf{bold}, and the second-best results are \underline{underlined}.}
\label{tab:ablation_incremental}
\resizebox{\textwidth}{!}{
\begin{tabular}{@{} cc ccc ccccccc @{}}
\toprule
\multirow{2}{*}{PTA} & \multirow{2}{*}{MHNM} & \multicolumn{3}{c}{L-CIRR} & \multicolumn{7}{c}{CIRR} \\
\cmidrule(lr){3-5} \cmidrule(lr){6-12}
 & & R@1 & R@5 & $\text{R}_{\text{s}}@1$ & R@1 & R@5 & R@10 & R@50 & $\text{R}_{\text{s}}@1$ & $\text{R}_{\text{s}}@2$ & $\text{R}_{\text{s}}@3$ \\
\midrule
 & & 71.68 & 94.71 & 89.19 & 34.94 & 67.04 & 77.74 & 93.95 & 61.95 & 82.05 & 92.00 \\
$\checkmark$ & & \underline{74.53} & \underline{95.60} & \underline{91.82} & \underline{37.06} & \underline{67.81} & \underline{79.69} & \underline{94.05} & \underline{66.53} & \underline{84.92} & \underline{92.84} \\
$\checkmark$ & $\checkmark$ & \textbf{88.35} & \textbf{99.26} & \textbf{96.10} & \textbf{40.82} & \textbf{71.64} & \textbf{81.25} & \textbf{94.84} & \textbf{71.42} & \textbf{87.88} & \textbf{95.06} \\
\bottomrule
\end{tabular}
}
\end{table}

\section{Conclusion}

We introduced L-CIRR, which extends CIRR with detailed multi-sentence descriptions while preserving its image pairs, and PACE, which combines progressive sentence-level accumulation with hard negative mining across intermediate query embeddings. Experiments show that existing CIR models improve when both training and evaluation use long-form texts, highlighting the value of detailed language for fine-grained retrieval. Ablation results demonstrate the incremental benefits of accumulation and multi-step mining. PACE leads on all reported L-CIRR metrics and several CIRR metrics among the compared methods, supporting transfer from long training descriptions to short test queries. We hope L-CIRR encourages further research on expressive retrieval queries and models that understand complex visual modifications.

\subsubsection*{Acknowledgments.}

This work was supported by the National Research Foundation of Korea (NRF) grant funded by the Korea government (MSIT) (No. RS-2026-25497410). This work was also supported by the National Research Foundation of Korea (NRF) grant funded by the Korea government (MSIT) (No. RS-2026-25522067). This work was also supported by the Institute of Information \& Communications Technology Planning \& Evaluation (IITP) grant funded by the Korea government (MSIT) (No. RS-2025-02219317, AI Star Fellowship, Kookmin University).

\bibliographystyle{splncs04}
\bibliography{references}

\end{document}


\title{Supplementary Material for
“Beyond Single Sentences: Composed Image Retrieval with Long-Form Modification Texts”}

\titlerunning{Composed Image Retrieval with Long-Form Modification Texts}

\author{Junyeong Jang \orcidlink{0009-0002-5797-241X} \and
Seongwon Lee\thanks{Corresponding author.} \orcidlink{0000-0002-7077-5595}}

\authorrunning{J.~Jang and S.~Lee}

\institute{School of Electrical Engineering, Kookmin University,
Seoul, South Korea\\
\email{\{junyoung0825, sungonce\}@kookmin.ac.kr}}

\maketitle

\renewcommand{\thesection}{\Alph{section}} 

\setcounter{figure}{5} 
\setcounter{table}{4} 
The supplementary materials are organized into the following five parts:
\begin{enumerate}
    \item \textbf{Limitations of Existing CIR Models on Long-Form Queries:} Evaluates CIRR-trained models on L-CIRR to examine their transfer to long-form queries.
    \item \textbf{Performance Analysis by Number of Input Sentences:} Reports the retrieval 
performance of PACE as a function of the number of sentences used during evaluation.
    \item \textbf{Computational Overhead:} Compares PACE with a single-pass baseline in training time, inference latency, peak inference memory, and retrieval accuracy.
    \item \textbf{Visualization of Hard Negative Set:} Illustrates the qualitative 
characteristics of the hard negative sets constructed during PACE 
training.
    \item \textbf{Prompt Used for Detailed Modification Text Generation:} Provides the full prompt template and the rationale behind its design.
    \item \textbf{Qualitative Comparison of Modification Texts:} Presents side-by-side 
examples that highlight the enhanced expressiveness and fine-grained details of 
L-CIRR texts relative to their CIRR counterparts.
\end{enumerate}

\section{Limitations of Existing CIR Models on Long-Form Queries}
\label{sec:long_form_transfer}

We evaluate CIRR-trained CaLa, TME, QuRe, and SPRC on L-CIRR to examine
their transfer from short modification texts to long-form queries.
CIRR and L-CIRR share the same image pairs, allowing us to evaluate these
models with detailed descriptions of the same retrieval targets.
\Cref{tab:short_to_long_transfer} reports the results. PACE trained on
L-CIRR is included as an in-domain reference; the training data are
specified explicitly for each method.

\begin{table}[!htb]
\centering
\caption{Retrieval performance on L-CIRR. The four existing models are trained
on CIRR and evaluated with L-CIRR queries. PACE is trained on L-CIRR and
serves as an in-domain reference. Recall values are percentages.}
\label{tab:short_to_long_transfer}
\setlength{\tabcolsep}{4pt}
\begin{tabular}{@{}llccc@{}}
\toprule
\textbf{Method} & \textbf{Training data} & \textbf{R@1} & \textbf{R@5} & $\mathbf{R}_{\mathbf{s}}$\textbf{@1} \\
\midrule
CaLa \cite{jiang2024cala} & CIRR & 42.00 & 74.41 & 69.58 \\
TME \cite{li2025learning} & CIRR & 46.11 & 76.61 & 73.00 \\
QuRe \cite{kwak2025} & CIRR & 47.52 & 78.64 & 74.53 \\
SPRC \cite{bai2024sentence} & CIRR & 46.97 & 77.37 & 76.11 \\
\midrule
\textbf{PACE} & L-CIRR & \textbf{88.35} & \textbf{99.26} & \textbf{96.10} \\
\bottomrule
\end{tabular}
\end{table}

The CIRR-trained models achieve R@1 scores between 42.00 and 47.52,
indicating limited transfer to the long-form setting. Together with the
improvements obtained when existing models are trained and evaluated on
L-CIRR (Table~3 of the main paper), these results support the role of
L-CIRR as both an evaluation benchmark and a training resource for
long-form CIR. Table~2 of the main paper compares all methods under
L-CIRR training.

\section{Performance Analysis by Number of Input Sentences}

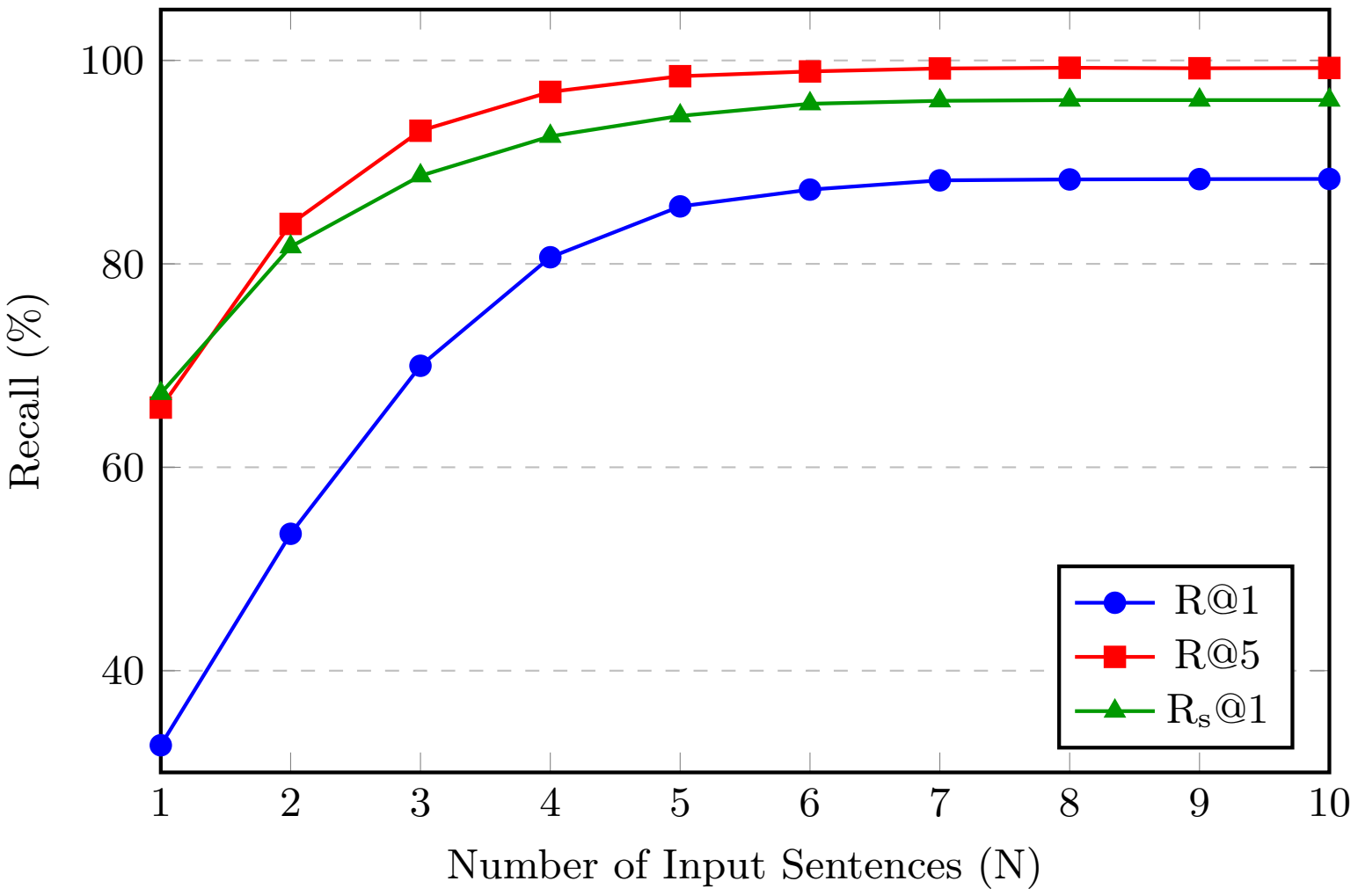
\begin{figure}[!t]
\centering
\begin{tikzpicture}
\begin{axis}[
    width=0.85\linewidth,
    height=0.6\linewidth,
    xlabel={Number of Input Sentences (N)},
    ylabel={Recall (\%)},
    xmin=1, xmax=10,
    ymin=30, ymax=105,
    xtick={1,2,3,4,5,6,7,8,9,10},
    legend pos=south east,
    ymajorgrids=true,
    grid style=dashed,
    thick
]

\addplot[
    color=blue,
    mark=*,
    mark options={solid},
    thick
]
coordinates {
    (1, 32.67)
    (2, 53.46)
    (3, 69.98)
    (4, 80.65)
    (5, 85.65)
    (6, 87.30)
    (7, 88.21)
    (8, 88.30)
    (9, 88.33)
    (10, 88.35)
};
\addlegendentry{R@1}

\addplot[
    color=red,
    mark=square*,
    mark options={solid},
    thick
]
coordinates {
    (1, 65.87)
    (2, 83.93)
    (3, 93.09)
    (4, 96.91)
    (5, 98.45)
    (6, 98.92)
    (7, 99.21)
    (8, 99.28)
    (9, 99.23)
    (10, 99.26)
};
\addlegendentry{R@5}

\addplot[
    color=green!60!black,
    mark=triangle*,
    mark options={solid},
    thick
]
coordinates {
    (1, 67.26)
    (2, 81.68)
    (3, 88.66)
    (4, 92.54)
    (5, 94.55)
    (6, 95.74)
    (7, 96.03)
    (8, 96.10)
    (9, 96.10)
    (10, 96.10)
};
\addlegendentry{$\text{R}_{\text{s}}@1$}

\end{axis}
\end{tikzpicture}
\caption{Effect of the number of input sentences (N) on L-CIRR retrieval performance of PACE at inference time.}
\label{fig:ablation_sentences}
\end{figure}

\Cref{fig:ablation_sentences} reports the retrieval performance of PACE on L-CIRR as a function of the number of input sentences N used at inference time. For each specified value of N, we retain only the first sentences for samples containing more than N sentences, while samples with fewer sentences are handled using the sentence-level masking mechanism described in Sec. 4.2 of the main paper. The setting N = 10 corresponds to the unconstrained case in which all sentences in each sample are used in full.

When only the first sentence is provided (N = 1), the model achieves an R@1 of 32.67, reflecting the inherent difficulty of fine-grained retrieval under minimal textual information. As N increases, performance improves consistently across all metrics, with R@1 rising from 32.67 at N = 1 to 88.35 at N = 10, and saturating beyond approximately N = 7 (88.21 at N = 7 versus 88.35 at N = 10). This trend suggests that PACE’s progressive accumulation mechanism effectively uses each additional sentence as it 
becomes available, rather than degrading or becoming unstable as more textual 
information is incorporated. The absence of any performance drop at intermediate 
sentence counts further suggests that the accumulated query embedding integrates 
newly introduced information without disrupting previously accumulated content. 
Together, these results indicate that PACE maintains stable and improving retrieval 
quality across the full range of text lengths encountered in L-CIRR, supporting its 
design goal of text-length-robust composed image retrieval.

\section{Computational Overhead}
\label{sec:computational_overhead}

We compare PACE with the single-pass baseline from the incremental
ablation study (Table~4 of the main paper). The baseline encodes the full
modification text in a single step and uses neither progressive text
accumulation nor multi-step hard negative mining. Both models are trained
on L-CIRR. \Cref{tab:computational_overhead} reports training time per
step, inference latency per query, peak inference memory, and L-CIRR R@1.

\begin{table}[!htb]
\centering
\caption{Computational cost and retrieval accuracy of the single-pass
baseline and PACE. Memory denotes peak usage during inference; R@1 is
reported as a percentage on L-CIRR.}
\label{tab:computational_overhead}
\setlength{\tabcolsep}{4pt}
\begin{tabular}{@{}lcccc@{}}
\toprule
\textbf{Method}
& \shortstack{\textbf{Training}\\\textbf{time}\\\textbf{(ms/step)}}
& \shortstack{\textbf{Inference}\\\textbf{latency}\\\textbf{(ms/query)}}
& \shortstack{\textbf{Peak inference}\\\textbf{memory}\\\textbf{(GB)}}
& \shortstack{\textbf{L-CIRR}\\\textbf{R@1}} \\
\midrule
Single-pass & 339.91 & 21.50 & 1.39 & 71.68 \\
PACE & 632.56 & 62.26 & 1.38 & \textbf{88.35} \\
\bottomrule
\end{tabular}
\end{table}

PACE improves R@1 by 16.67 percentage points, from 71.68 to 88.35.
This gain comes with approximately $1.86\times$ the training time per
step and $2.90\times$ the inference latency of the single-pass baseline.
Peak inference memory remains comparable (1.38\,GB for PACE versus
1.39\,GB for the baseline). These measurements describe the overall
cost of PACE relative to the baseline, rather than isolating the cost of
each component. Under the measured configuration, the main trade-off
is increased computation time for improved retrieval accuracy, with
little change in peak inference memory.

\begin{figure}[!t]
\centering
\includegraphics[trim=0cm 10cm 0cm 0cm, clip, width=1\textwidth]{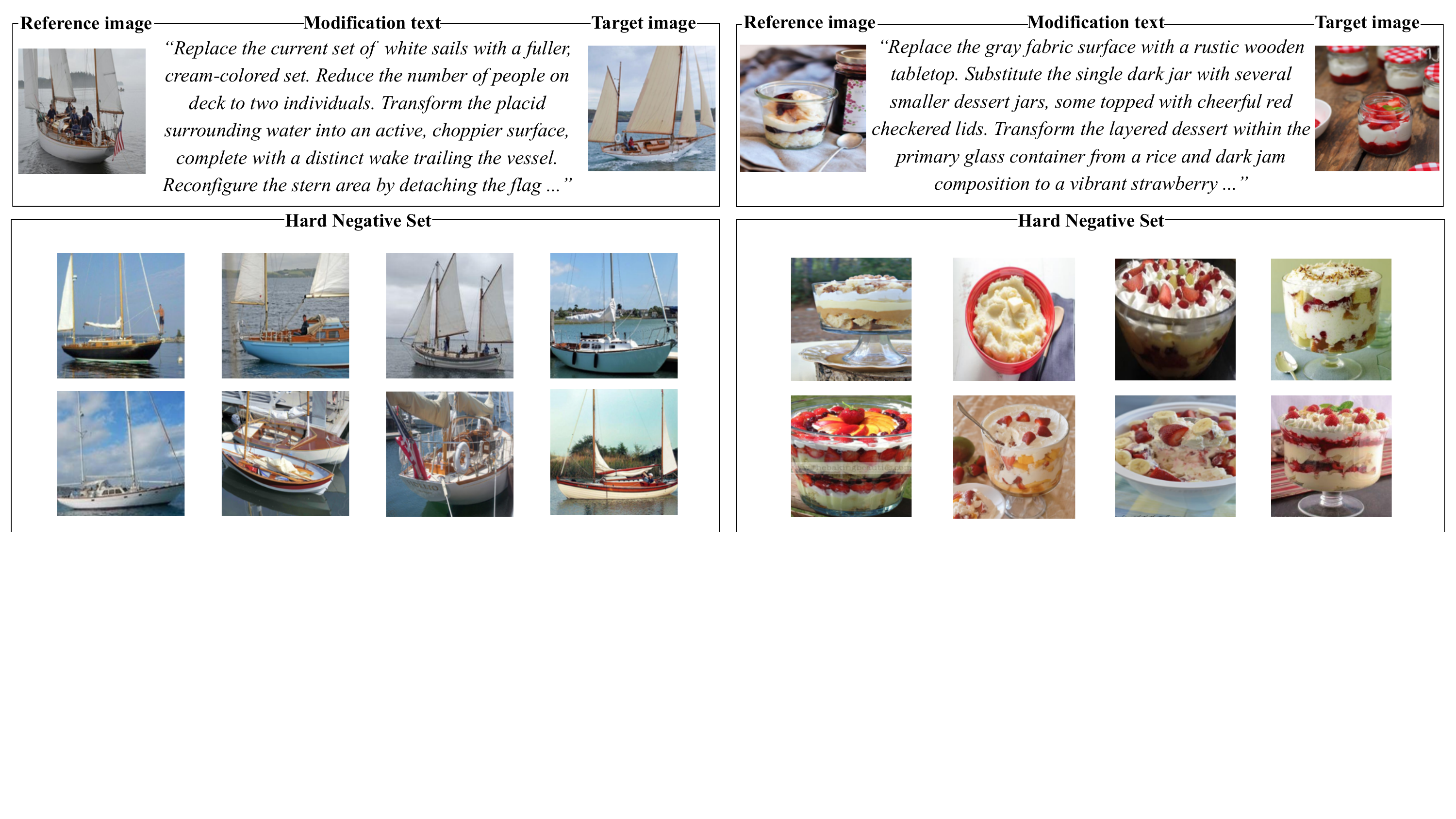}
\caption{Visualization of the hard negative set constructed during the first hard negative mining phase for two representative L-CIRR training samples. For each sample, the hard negative set consists of gallery images that rank higher than the positive target at one or more accumulation steps, sharing similar object categories, compositions, and background contexts while differing in subtle attributes.}
\label{fig:4}
\end{figure}

\section{Visualization of Hard Negative Set}

\Cref{fig:4} shows hard negative sets from the first mining phase for two L-CIRR training samples (Sec. 4.3 of the main paper). The negatives share object categories, compositions, and background contexts with the target while differing in finer attributes. These examples illustrate visually similar distractors that require fine-grained discrimination.

\section{Prompt Used for Detailed Modification Text Generation}

\begin{figure}[!t]
\centering
\includegraphics[trim=0cm 12cm 35cm 0cm, clip,width=0.6\columnwidth]{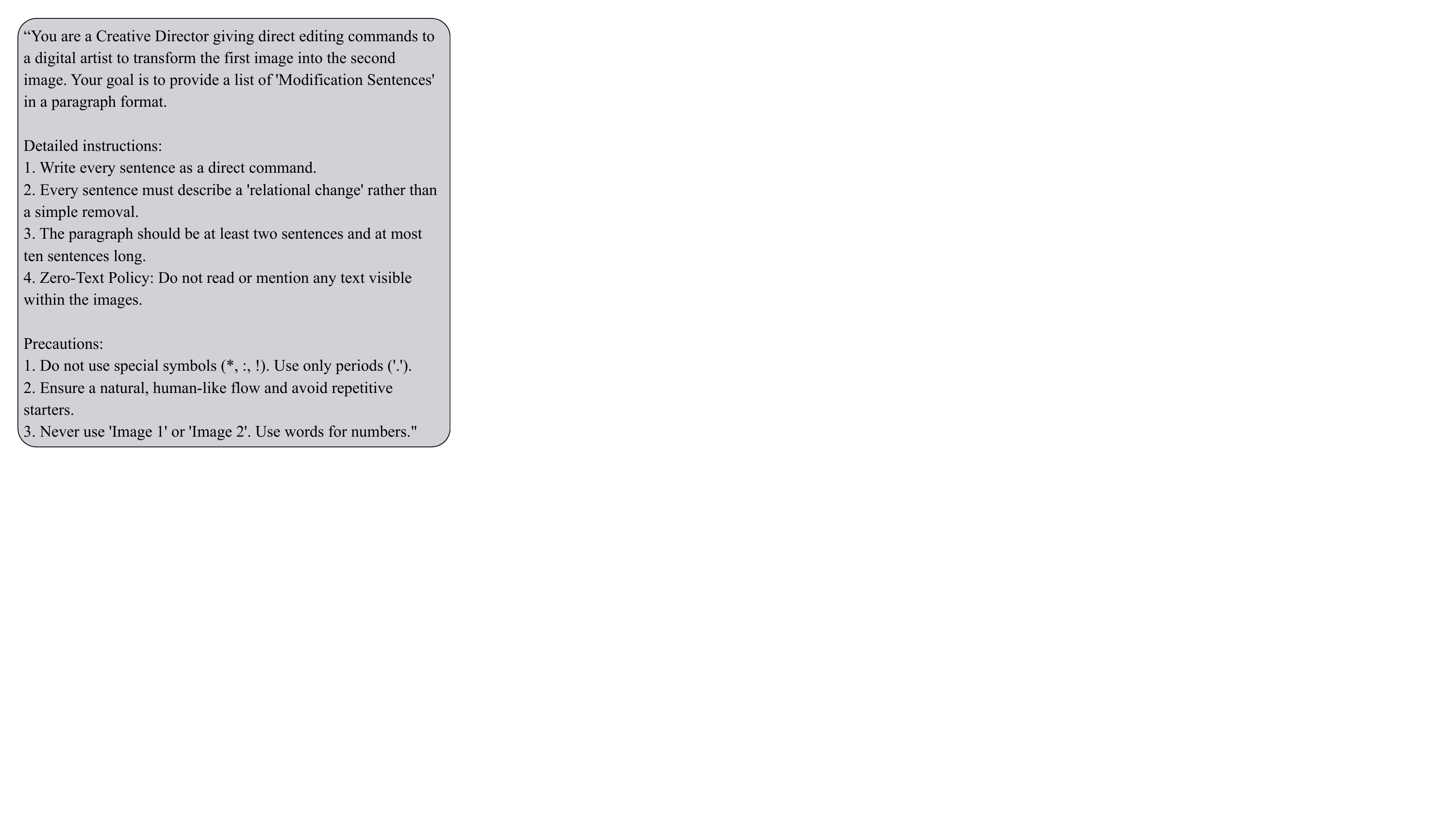}
\caption{Prompt used to generate long-form modification texts for L-CIRR.}
\label{fig:prompt} 
\end{figure}

\Cref{fig:prompt} shows the prompt used to generate long-form modification
texts $T_l$ for L-CIRR. The model assumes the role of a Creative Director
issuing editing commands to transform the reference image $I_r$ into the
target image $I^+$. This framing is intended to elicit natural, coherent editing
instructions, following the broader use of role prompting in language models
\cite{li2023camel, wang2024rolellm}.

\section{Qualitative Comparison of CIRR and L-CIRR Modification Texts}

\begin{figure}[!t]
\centering
\includegraphics[trim=0cm 10cm 0cm 0cm, clip,width=1\textwidth]{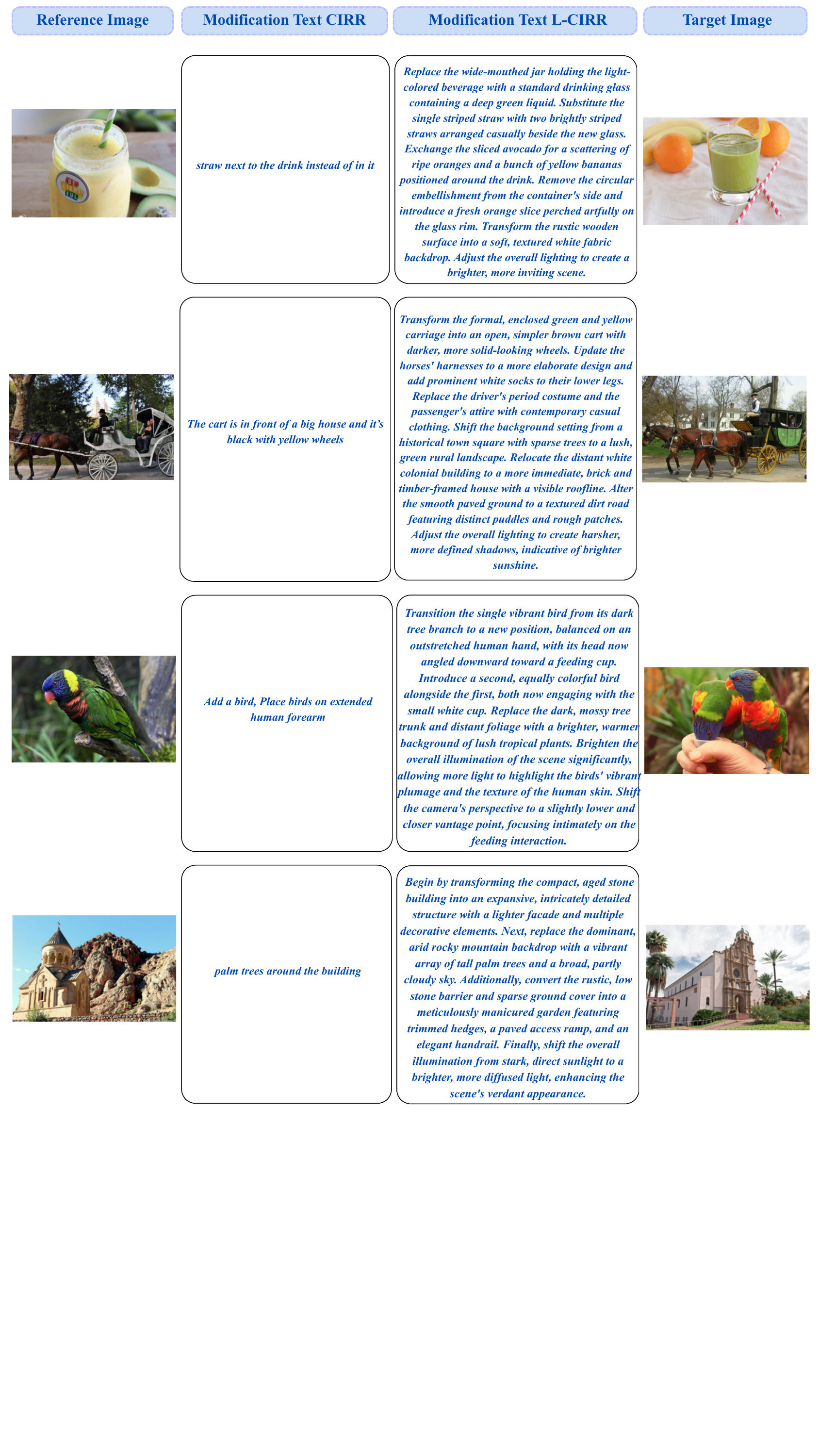}
\caption{Comparison of CIRR and L-CIRR modification texts for the same reference–target image pairs.}
\label{fig:qualitative} 
\end{figure}

\Cref{fig:qualitative} presents side-by-side comparisons of CIRR \cite{liu2021image} and L-CIRR modification 
texts for the same image pairs. While CIRR annotations consist of brief, ambiguous 
phrases that capture only a single surface-level attribute, L-CIRR texts provide 
comprehensive, multi-sentence descriptions that systematically address multiple 
visual dimensions of the modification, including object attributes, spatial 
relationships, background context, and lighting conditions.

As illustrated in the first example, the CIRR annotation reads simply ``straw next 
to the drink instead of in it'', describing only a single attribute change while 
leaving the remaining visual differences entirely unspecified. In contrast, the 
corresponding L-CIRR text provides a detailed sequence of editing commands that 
covers the replacement of the container, the change in beverage color, the 
substitution of straws, the exchange of surrounding fruits, and the transformation 
of the background surface, thereby describing a broader range of changes between the reference and target images.

\bibliographystyle{splncs04}
\bibliography{references}